\documentclass[11pt]{article}
\usepackage[margin=1in]{geometry}
\usepackage[T1]{fontenc}
\usepackage{lmodern}
\usepackage{amsmath,amssymb}
\usepackage{graphicx}
\usepackage{booktabs}
\usepackage[numbers,sort&compress]{natbib}
\usepackage{xcolor}
\usepackage{microtype}
\usepackage[colorlinks=true,linkcolor=blue!50!black,citecolor=blue!50!black,urlcolor=blue!50!black]{hyperref}
\usepackage[capitalise,noabbrev]{cleveref}

\newcommand{\md}{m_d}
\newcommand{\Lm}{L_m}

\title{Hyperparameter Transfer for Muon under CompleteP:\\ Width, Depth, and Training Length at Small Scale}
\author{Shane Tarlton} 

\begin{document}
\maketitle

\begin{abstract}
CompleteP extends the Maximal Update Parameterization ($\mu$P) to depth, so that hyperparameters tuned on a small model
transfer to wider and deeper ones. It was derived and validated for AdamW. Many recent training runs instead use
Muon, which orthogonalizes the update of each hidden weight matrix, combined with AdamW for the remaining parameters.
We test whether CompleteP's transfer survives this optimizer swap, using 1{,}242 training runs of GPT-style models
(1.5M--59M parameters) on FineWeb-edu. With Muon's update rescaled to match AdamW's RMS (as in the Kimi recipe), the
standard AdamW $\mu$P width rule transfers the learning rate from width 128 to 1024: the optimum moves $+0.03$ octaves
per width doubling, and reusing it costs at most $0.008$ in validation loss. The spectral alternative (hidden learning
rate $\propto 1/\sqrt{\md}$) drifts by $-0.35$ octaves per doubling at 1k steps; the gap between the two rules is about
ten times the seed-to-seed spread, although the spectral rule's practical cost is modest (mean regret 0.011). Across
depth, CompleteP's $\alpha=1$ rule with no depth factor on Muon's learning rate transfers from 4 to 32 layers (per-seed
drift $+0.01$ and $+0.08$), while $\alpha=\tfrac12$ drifts steadily and its blocks become lazy. Training length matters:
the optimal learning rate falls about 0.86 octaves per doubling of training steps (1k--11k), and the Muon-paper rule's
advantage disappears with longer training: at 1k steps the spectral rule's best loss is $0.037$ nats worse at width 512,
by 4k steps the two rules tie, and at 8k--11k steps the spectral rule is slightly ahead (by up to $0.01$ nats; 6 of 6 seed pairs, most
differences within seed noise). This points to training length as part of the reason recent work, using much longer runs, prescribes the spectral
rule; decoupling weight decay from the learning rate does not explain the difference at
1k steps. Finally, tuned NorMuon improves on Muon by about $0.01$ nats at
depths 8 and 16 but not at depth 4 (2 seeds). We summarize width and length effects in a fitted transfer law and test it,
with predictions registered in advance, on IBM's TabFormer credit-card transactions: 3 of 8 registered predictions held.
The registered metric, loss on held-out users, proved nearly insensitive to the learning rate because the models memorize
the training users. On an exploratory, unregistered metric (training users' windows, mostly unseen in training), width
transfer at 1k--4k steps and depth transfer resemble the text results, while the training-length coefficients do not. Code, including the \texttt{cpmuon} PyTorch library, and every run's results are released.
\end{abstract}

\section{Introduction}

Tuning the learning rate of a large model directly is expensive. Parameterizations such as
$\mu$P~\citep{yang2022tp5} and its depth extensions~\citep{yang2023tp6,bordelon2023depthwise} let practitioners tune a small
proxy and reuse its hyperparameters at scale. CompleteP~\citep{dey2025completep} is a recent depth extension that scales
each residual branch by $L^{-1}$ and argues that this is the only depth scaling under which every layer keeps learning
features (is not ``lazy'') as depth grows. Its rules were derived for AdamW.

At the same time, Muon~\citep{jordan2024muon}, which replaces each hidden matrix's momentum update with its nearest
semi-orthogonal matrix, has become a common alternative to AdamW for language-model pretraining. Two recipes make it
practical at scale: rescaling the orthogonalized update by $0.2\sqrt{\max(m,n)}$ so its RMS matches AdamW's~\citep{liu2025muonscalable},
and keeping AdamW for embeddings, normalization gains and biases. \citet{essential2025muon} showed that with this
rescaling, Muon combined with $\mu$P transfers hyperparameters across width, with models up to four billion parameters. Whether CompleteP's depth rules
carry over to Muon, and which width rule is right, are open: two recent analyses prescribe a different width scaling for
Kimi-scaled Muon~\citep{qiu2025matrix,zheng2026spectral}.

This report asks a practical question: \emph{for a Muon/AdamW hybrid under CompleteP, which scaling rules let a learning
rate tuned on a small model transfer across width, depth and training length?} Our contributions are:

\begin{enumerate}
  \item An open implementation of CompleteP~\citep{eleuther2025nanogptmup} with a Muon/AdamW hybrid, including per-group
        learning-rate, weight-decay and $\epsilon$ rules (\cref{tab:groups}) and a resumable multi-GPU sweep runner.
  \item \textbf{Width:} with Kimi-scaled Muon, the AdamW $\mu$P table (hidden learning rate $\propto 1/\md$) transfers from width
        128 to 1024; the spectral rule ($\propto 1/\sqrt{\md}$) does not at 1k steps; without $\mu$P the optimum moves
        about 0.6 octaves per width doubling (\cref{sec:width}).
  \item \textbf{Depth:} CompleteP $\alpha=1$ with no depth factor on Muon's learning rate transfers from 4 to 32 layers; a
        2-layer proxy sits about half an octave low; $\alpha=\tfrac12$ drifts and its blocks become lazy (\cref{sec:depth}).
  \item \textbf{Training length:} the optimal learning rate falls with training length, and the Muon-paper rule's advantage
        over the spectral rule vanishes by 4k steps and slightly reverses by 8k--11k, a candidate explanation for the
        disagreement with~\citep{qiu2025matrix,zheng2026spectral}; at 1k steps, weight-decay coupling is not (\cref{sec:length}).
  \item \textbf{Muon variants:} tuned NorMuon~\citep{li2025normuon} beats Muon by about 0.01 nats at depths 8 and 16 but not at
        depth 4; Polar Express coefficients~\citep{amsel2025polar} do not help at this scale (\cref{sec:variants}).
  \item \textbf{A transfer law and an out-of-domain test:} one equation for the optimal learning rate against width and
        training length (\cref{sec:law}), tested with registered predictions on synthetic credit-card transactions: 3 of 8
        held; on an exploratory metric the width and depth parts resemble the text results and the training-length parts
        do not (\cref{sec:tabformer}).
  \item \textbf{\texttt{cpmuon}:} a tested PyTorch library that applies these rules to any pre-LN transformer, with exact
        parity to the code behind every result here.
\end{enumerate}

Our models are small (at most 59M parameters) and trained briefly (4M--66M tokens per run). We therefore present these as
small-scale evidence and practical guidance.

\section{Background}
\label{sec:background}

\paragraph{Width and depth parameterization.} Let $\md = d/d_{\text{base}}$ be the width multiplier and
$\Lm = L/L_{\text{base}}$ the depth multiplier. $\mu$P~\citep{yang2022tp5} initializes hidden weights with variance
$\propto 1/\md$, multiplies output logits by $1/\md$, uses $1/d_{\text{head}}$ attention scaling, and, for Adam, scales
hidden learning rates by $1/\md$. CompleteP~\citep{dey2025completep} adds a residual multiplier and depth factors:
\begin{equation}
  h_{\ell+1} = h_\ell + \Lm^{-\alpha} f_\ell(h_\ell), \qquad
  \eta_{\text{hidden}} = \eta_{\text{base}}\, \md^{-1} \Lm^{\alpha-1}, \qquad
  \epsilon_{\text{hidden}} = \epsilon_{\text{base}}\, \md^{-1} \Lm^{-\alpha},
  \label{eq:completep}
\end{equation}
with $\alpha=1$ (``CompleteP'') or $\alpha=\tfrac12$ (the $\sqrt{L}$ scaling of earlier depth-$\mu$P work).

\paragraph{Muon.} For a hidden weight $W\in\mathbb{R}^{m\times n}$ with gradient $G_t$, the Muon/Kimi update is
\begin{equation}
  M_t = \beta M_{t-1} + G_t,\quad O_t = \mathrm{NS}_5(G_t + \beta M_t),\quad
  W_{t+1} = W_t - \eta_t\big(0.2\sqrt{\max(m,n)}\, O_t + \lambda W_t\big),
  \label{eq:muon}
\end{equation}
where $\mathrm{NS}_5$ is five quintic Newton--Schulz iterations approximating the orthogonal polar factor, $\beta=0.95$,
and the factor $0.2\sqrt{\max(m,n)}$ gives the update an RMS of about 0.2, comparable to AdamW~\citep{liu2025muonscalable}.

\paragraph{Which width rule for Muon?} Under~\eqref{eq:muon} with a full-rank $O_t$, $\|O_t\|_{\text{op}}\approx 1$, so the
spectral condition for feature learning~\citep{yang2023spectral}, $\|\Delta W\|_{\text{op}} = \Theta(1)$ for square hidden
matrices, suggests $\eta \propto 1/\sqrt{\md}$. \citet{zheng2026spectral} derive exactly this for Kimi-scaled Muon, and
\citet{qiu2025matrix} report that Kimi scaling combined with the Adam $\mu$P factor $1/\md$ transfers poorly. In contrast,
\citet{essential2025muon} combine Kimi-scaled Muon with $\mu$P successfully at up to four billion parameters. We call these the
\emph{Muon-paper rule} ($1/\md$) and the \emph{spectral rule} ($1/\sqrt{\md}$) and compare them directly.

\section{Experimental setup}
\label{sec:setup}

\paragraph{Model and data.} We use nanoGPT with pre-LayerNorm blocks, GELU MLPs ($4\times$ expansion), head dimension 64,
tied input/output embeddings and context length 128, reimplementing CompleteP from the reference code~\citep{eleuther2025nanogptmup}.
Data is a 46.6M-token sample of FineWeb-edu\footnote{\url{https://huggingface.co/datasets/HuggingFaceFW/fineweb-edu}, \texttt{sample-10BT}.}
tokenized with a byte-level BPE (vocabulary 8{,}192) trained on the first 30M characters; 45.2M tokens are used for training
and 1.36M tokens from held-out documents for validation. Training windows are sampled at random positions; most runs see
4.1M tokens (0.09 epochs) and the longest 45M (one epoch). Validation loss is estimated on 20 random batches
($\approx$82k tokens) of the validation split. For the 1k-step sweeps the median gap between loss on training windows and
on validation documents is $-0.007$, so memorization does not affect them; the gap grows for longer runs (\cref{sec:length}).

\paragraph{Optimizer.} Hidden matrices (attention Q/K/V, attention output, both MLP matrices) use Muon~\eqref{eq:muon}, with
Q, K and V orthogonalized as separate blocks; embeddings, LayerNorm gains and biases use AdamW with $\beta=(0.9,0.95)$.
\Cref{tab:groups} lists every group's multipliers. Weight decay is decoupled with $\lambda_{\text{base}}=0.1$, scaled so that
$\eta\lambda$ is constant in width. The schedule is 10\% linear warmup then cosine decay to $0.1\times$ the peak; batch
size is 32 sequences (4{,}096 tokens); gradients are clipped at norm 1.0.

\begin{table}[t]
\centering
\caption{Optimizer groups and their multipliers relative to the base model. $w(\md)$ is $1/\md$ (Muon-paper rule) or
$1/\sqrt{\md}$ (spectral rule). AdamW rows follow the CompleteP reference implementation exactly.}
\label{tab:groups}
\small
\begin{tabular}{lllll}
\toprule
Group & Optimizer & LR multiplier & Weight decay & Adam $\epsilon$ \\
\midrule
Embeddings (tied with unembedding) & AdamW & 1 & $\lambda$ & $\epsilon/\md$ \\
Hidden weights (attention, MLP) & Muon & $w(\md)\,\Lm^{\alpha-1}$ & $\lambda / w(\md)$ & -- \\
Hidden LayerNorm gains, biases & AdamW & $\Lm^{\alpha-1}$ & 0 & $\epsilon\,\md^{-1}\Lm^{-\alpha}$ \\
Final LayerNorm & AdamW & 1 & 0 & $\epsilon/\md$ \\
\bottomrule
\end{tabular}
\end{table}

\paragraph{Sweeps and base shapes.} The base shape is width 128 and depth 2. Width sweeps use depth 4 and widths
128--1024; depth sweeps use width 128 and depths 2--32. Each configuration is trained at 8 base learning rates
$2^{-10},\dots,2^{-3}$ for 1{,}000 steps unless stated. Key comparisons use 2--3 seeds that share data order, so
differences can be paired.

\paragraph{Metrics.} The optimal learning rate at each size is the minimum of a quadratic fit in $\log_2\eta$ through the
best grid point and its two neighbours. \emph{Drift} is the slope of the optimal $\log_2\eta$ against $\log_2$(size), in
octaves per doubling; 0 means the optimum stays put. \emph{Regret} is the validation-loss increase at a given size from
using the smallest model's optimal learning rate instead of that size's own, read off a local quadratic fit; we report
the mean over all sizes (including the base size, where it is a small fit artifact of up to 0.008) and the worst case.
Optima on the edge of the grid are flagged and excluded from fits. We treat $|\text{drift}| < 0.25$ and mean regret
$< 0.01$ nats as successful transfer; these thresholds are conventions, not significance tests.

\paragraph{Compute.} All runs used Kaggle's free tier (two NVIDIA T4 GPUs, fp32): 1{,}242 runs, 9.9B training tokens,
69.1 GPU-hours. A job runner caches every finished run, so experiments resume across 12-hour sessions.

\section{Results}

\subsection{Activations stay size-independent under CompleteP}
\label{sec:coord}

\begin{figure}[t]
\centering
\includegraphics[width=\linewidth]{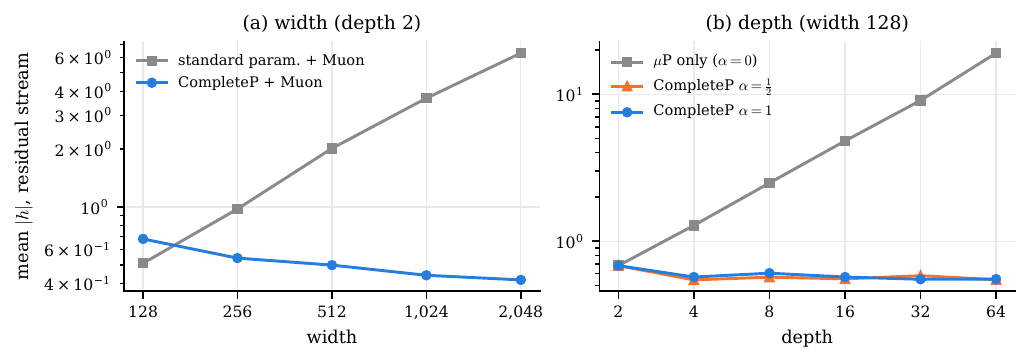}
\caption{Coordinate check: mean $|h|$ of the residual stream after 9 updates at learning rate $2^{-6}$.
(a) Width at depth 2 (widths up to 2048; these short runs are not counted in the 1{,}242). (b) Depth at width 128.}
\label{fig:coord}
\end{figure}

\Cref{fig:coord} shows the standard coordinate check: the mean absolute residual-stream activation after 9 updates
at a fixed learning rate. Without $\mu$P it grows with width (exponent $+0.92$ per doubling); under CompleteP with
Muon it stays nearly flat ($-0.17$ for the Muon-paper rule, a mild shrink, and $0.00$ for the spectral rule). This early
check slightly favours the spectral rule; the 1k-step sweeps below favour the Muon-paper rule, a first hint that the
right width rule depends on training length (\cref{sec:length}). With $\mu$P but no residual scaling
it grows with depth ($+0.96$); with $\alpha=\tfrac12$ or $\alpha=1$ it stays flat ($-0.04$, $-0.05$). Under $\alpha=\tfrac12$
the individual branch outputs shrink with depth ($-0.33$ and $-0.44$ for attention and MLP), an early sign of the
laziness discussed in \cref{sec:depth}.

\subsection{Width: the AdamW \texorpdfstring{$\mu$}{mu}P table transfers with Kimi-scaled Muon}
\label{sec:width}

\begin{figure}[t]
\centering
\includegraphics[width=\linewidth]{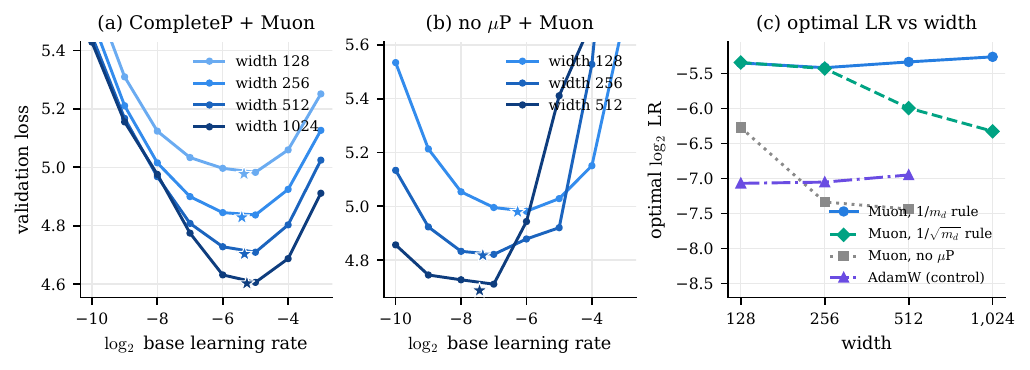}
\caption{Width transfer at depth 4, 1{,}000 steps. (a, b) Validation loss versus base learning rate per width; stars mark the
fitted optimum. (c) Optimal learning rate versus width for each parameterization (seed-averaged for the two Muon rules).}
\label{fig:width}
\end{figure}

\Cref{fig:width} and \cref{tab:transfer} summarize the width sweeps. Under CompleteP with the Muon-paper rule, the
loss-versus-learning-rate curves share a minimum from width 128 to 1024 (drift $+0.03$; worst regret $0.008$). Without
$\mu$P the optimum falls by about 0.6 octaves per width doubling ($-6.27$, $-7.33$, $-7.43$ at widths 128, 256, 512) and
reusing the small model's learning rate costs up to 0.17 nats. Tuned separately at each width, the no-$\mu$P model reaches
losses as good as CompleteP's (4.687 vs 4.703 at width 512): what fails is transfer, not trainability. The re-tuned AdamW control (warmup 25\%, $\beta_2=0.99$; \cref{app:adamw}) transfers almost perfectly (drift
$+0.06$, regret $0.0002$), which confirms that the pipeline reproduces known $\mu$P behaviour.

The spectral rule drifts by $-0.35$: its optimum falls from $-5.34$ to $-6.32$ in $\log_2\eta$ between widths 128 and 1024.
With two seeds per rule, the per-seed drifts are $+0.03$ and $+0.05$ for the Muon-paper rule versus $-0.39$ and $-0.32$
for the spectral rule; the gap in $|\text{drift}|$ is $0.32$, against a seed-to-seed spread of $0.034$ (two seeds per rule,
so this spread is itself rough). The practical cost of the spectral rule is modest at these widths: mean regret 0.011,
worst 0.024. If both rules are read as measurements of the same underlying exponent $x$ in
$\eta_{\text{hidden}}\propto \md^{x}$, the data imply $x\approx -0.91$ at 1{,}000 steps. \Cref{sec:length} shows that this
exponent depends on training length.

\begin{table}[t]
\centering
\caption{Transfer metrics at 1{,}000 steps. Width sweeps at depth 4 (widths 128--1024 and 2 seeds for the two Muon rules;
widths 128--512 and 1 seed otherwise); depth sweeps at width 128 scored from a 4-layer base (depths 4--32; 2 seeds for the
Muon variants, 1 for AdamW). Drift in octaves per doubling; mean regret includes the base size.}
\label{tab:transfer}
\small
\begin{tabular}{llrrr}
\toprule
Axis & Variant & Drift & Mean regret & Worst regret \\
\midrule
Width & CompleteP + Muon, Muon-paper rule ($1/\md$) & $+0.03$ & 0.006 & 0.008 \\
      & CompleteP + Muon, spectral rule ($1/\sqrt{\md}$) & $-0.35$ & 0.011 & 0.024 \\
      & Standard parameterization + Muon & $-0.58$ & 0.073 & 0.170 \\
      & CompleteP + AdamW (control) & $+0.06$ & 0.000 & 0.000 \\
\midrule
Depth & CompleteP $\alpha=1$ + Muon & $+0.04$ & 0.004 & 0.006 \\
      & $\mu$P only ($\alpha=0$) + Muon & $+0.04$ & 0.006 & 0.008 \\
      & CompleteP $\alpha=\tfrac12$ + Muon & $+0.25$ & 0.008 & 0.020 \\
      & CompleteP $\alpha=1$ + AdamW (control) & $+0.17$ & 0.016 & 0.050 \\
\bottomrule
\end{tabular}
\end{table}

\subsection{Depth: \texorpdfstring{$\alpha=1$}{alpha=1} transfers from a 4-layer base, and \texorpdfstring{$\alpha=\tfrac12$}{alpha=1/2} goes lazy}
\label{sec:depth}

\begin{figure}[t]
\centering
\includegraphics[width=\linewidth]{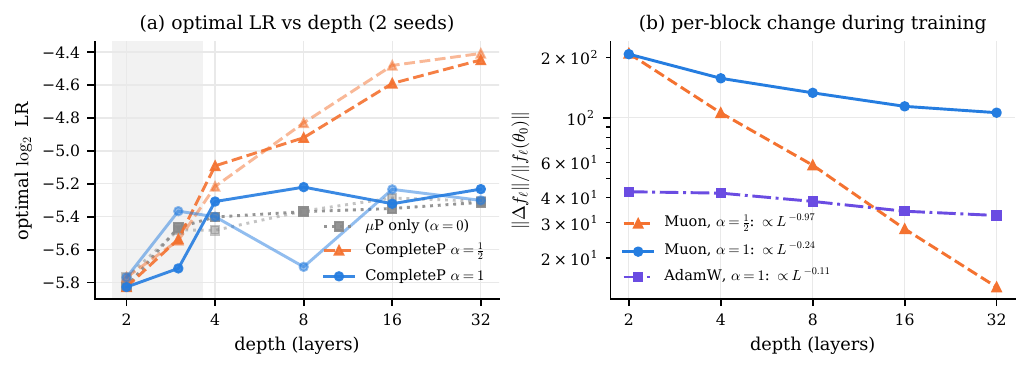}
\caption{Depth at width 128. (a) Optimal learning rate versus depth for two seeds (faint: seed 1); the shaded region marks
the shallow regime. (b) Relative change of each block's function during training, averaged over blocks.}
\label{fig:depth}
\end{figure}

\Cref{fig:depth}a shows the optimal learning rate against depth for two seeds. With CompleteP $\alpha=1$ and no depth factor
on Muon's learning rate, the optimum is flat from 4 to 32 layers (per-seed drift $+0.01$ and $+0.08$; mean regret 0.004).
With $\alpha=\tfrac12$, whose hidden learning rate is scaled by $\Lm^{-1/2}$, the optimum rises steadily
($+0.23$ and $+0.28$ per doubling), though its regret stays small at these depths (mean 0.008, worst 0.020). $\mu$P without
residual scaling ($\alpha=0$) also transfers the learning rate ($+0.03$, $+0.06$); like $\alpha=1$, it applies no depth
factor to the hidden learning rate. This is consistent with the hidden-learning-rate depth factor deciding transfer for
Muon, but $\alpha=\tfrac12$ also differs in its residual scaling, and we did not run an ablation that changes only the
learning-rate factor.

All variants share a shift of about half an octave between depth 2 and depth 3--4 (\cref{fig:depth}a, shaded): a 2-layer
model's optimum ($-5.8$) sits below the deeper models' ($-5.2$ to $-5.4$). The AdamW control shows the same shift. Scored
from a 2-layer base, $\alpha=1$ passes only narrowly (mean regret 0.009, worst 0.014; excluding the base size the mean is
0.011); scored from a 4-layer base it passes clearly (mean 0.004, worst 0.006). We therefore recommend tuning on a proxy with at least 4 layers, as \citet{mlodozeniec2025completed} and
\citet{zheng2026spectral} do.

\Cref{fig:depth}b measures laziness directly: the relative change of each block's function during training,
$\|f_\ell(\theta_T)-f_\ell(\theta_0)\|/\|f_\ell(\theta_0)\|$, evaluated on the trained network's inputs to that block.
Under $\alpha=\tfrac12$ it falls as $L^{-0.97}$; under $\alpha=1$ as $L^{-0.24}$. This is the qualitative separation
CompleteP predicts~\citep{dey2025completep}, now observed with Muon (one seed). Consistent with this, $\alpha=1$ gave the
lowest loss at every depth $\ge 4$ for both seeds, although the margins over $\alpha=0$ are small (at depth 32: 4.866 vs
4.879 for seed 0, 4.877 vs 4.881 for seed 1). The AdamW control, by contrast, did not transfer well across depth in our
setting (worst regret 0.050 from a 4-layer base), and its best loss did not improve with depth (5.26 at 4 layers, 5.28 at 32);
we attribute this to the short schedule but have not tested it.

\subsection{Zero-shot transfer to a larger model}
\label{sec:target}

\begin{figure}[t]
\centering
\includegraphics[width=\linewidth]{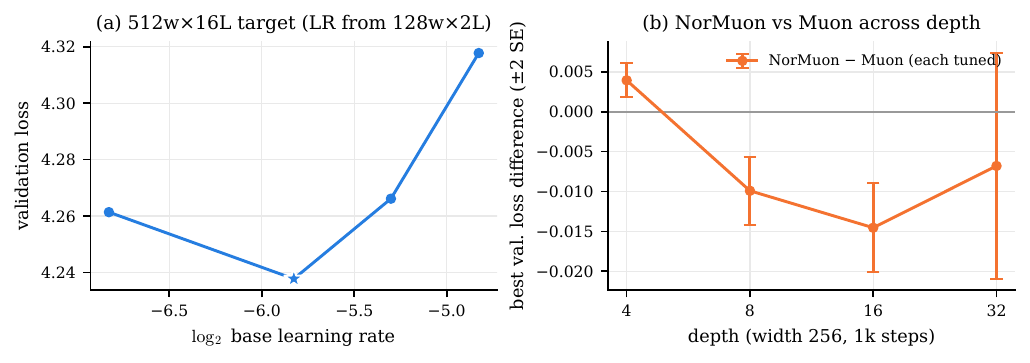}
\caption{(a) The 512w$\times$16L target trained at the learning rate transferred from 128w$\times$2L (star) and at
neighbouring learning rates. (b) NorMuon's best validation loss minus Muon's, each tuned over 5 learning rates, at width
256 and 1{,}000 steps (2 paired seeds; $\pm 2$ SE).}
\label{fig:target}
\end{figure}

We trained a 512-wide, 16-layer model ($4\times$ wider and $8\times$ deeper than the base) for 2{,}000 steps at the learning
rate tuned on the base shape, with no further tuning (\cref{fig:target}a). The transferred learning rate gave validation
loss 4.238, better than half of it (4.261) or double it (4.318). At their own transferred learning rates, the same model
trained with CompleteP + Muon reached 4.24, with standard parameterization + Muon 4.52, and with CompleteP + AdamW 4.69. The
train/validation gaps were small (+0.02 to +0.05). The AdamW gap is large, and we caution against reading it as Muon's
advantage at scale: these are short runs, and AdamW was tuned only over learning rate, warmup and $\beta_2$.

\subsection{Training length shifts both the optimal learning rate and the width scaling}
\label{sec:length}

\begin{figure}[t]
\centering
\includegraphics[width=\linewidth]{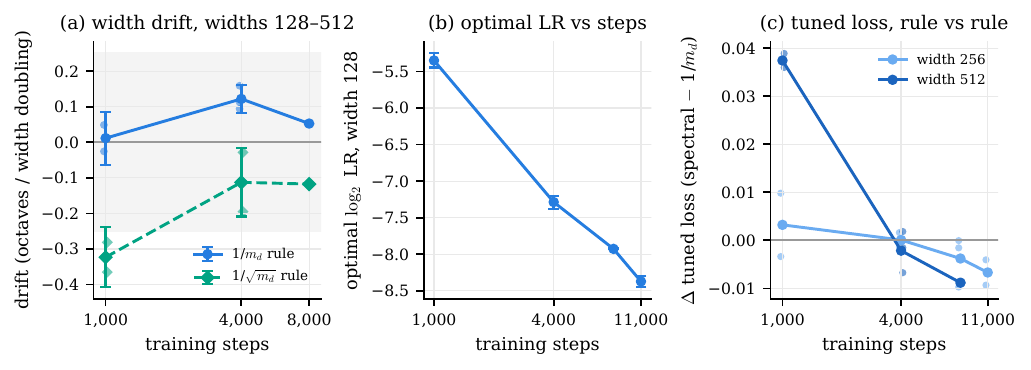}
\caption{Training length. (a) Width drift of the optimal learning rate (widths 128--512 at 1k and 4k steps; 128 and 512 at
8k) for each rule; small markers are individual seeds, error bars $\pm 2$ SE, grey band the $\pm 0.25$ transfer threshold.
(b) Optimal learning rate at width 128 versus training steps. (c) Best validation loss reached by the spectral rule minus
the Muon-paper rule, each tuned over the learning-rate grid, paired by seed (small markers: seeds; 512 at 8k: one seed).
Below zero the spectral rule trains the better model.}
\label{fig:length}
\end{figure}

\Cref{fig:length} repeats the width sweeps at 4{,}000, 8{,}000 and 11{,}000 steps (the last is about one epoch). Three
effects appear.

First, the optimal learning rate falls with training length: at width 128 it moves from $-5.35$ (1k steps) to $-7.29$ (4k)
$-7.93$ (8k) and $-8.37$ (11k), about 0.86 octaves per doubling of steps (\cref{fig:length}b). For CompleteP + Muon, a learning rate
tuned on short runs is therefore too high for long ones.

Second, the width drift of both rules rises with training length (\cref{fig:length}a). From 1k to 4k steps the Muon-paper
rule moves from $+0.01$ to $+0.12$ ($+0.11 \pm 0.04$) and the spectral rule from $-0.32$ to $-0.11$ ($+0.21 \pm 0.06$).
Fitting $\text{drift} = s \log_2(\text{steps}) + c_{\text{rule}}$ with a separate offset per rule gives
$s = +0.080 \pm 0.021$ per doubling of steps over 1k--4k (10 fits), and $s = +0.057 \pm 0.019$ including the
8k point (12 fits). These standard errors are optimistic: each drift comes from three widths, the width-128 runs are
shared between the two rules (they are the same model at $\md=1$), and the learning-rate grids differ between training
lengths. Still, from 1k to 4k steps both rules shift in the same direction in every seed: as training lengthens, the optimal hidden learning
rate shrinks less steeply with width, i.e.\ moves toward the spectral rule.

To test whether this drift shift continues, we added widths 128 and 256 at 8k steps (3 seeds) and 11k steps (2 seeds).
With only two widths the drift is noisy (seed-to-seed standard deviation about 0.1) and shows no trend: the within-rule
slope is $+0.04 \pm 0.03$ per doubling of steps over 1k--4k and $+0.01 \pm 0.07$ over 4k--11k. This pair of widths turned
out to be a weak test. At 1k steps the spectral rule's drift between widths 128 and 256 is only $-0.09$, against $-0.32$
across 128--512, so most of its drift appears above width 256. The drift data alone therefore cannot tell whether the
shift continues or levels off.

Third, the gap between the two rules' best losses closes with training length (\cref{fig:length}c). For
each rule, width and seed we take the best validation loss over the learning-rate grid. At 1k steps the spectral rule is
worse by $0.037$ nats at width 512 (both seeds); at 4k steps the two rules are tied ($-0.002$ at width 512; seeds range from $+0.002$ to $-0.007$); at 8k
steps the spectral rule is ahead by $0.009$ at width 512 (one seed) and $0.004$ at width 256, and at 11k steps by $0.007$ at
width 256. All six seed pairs at 8k--11k (five at width 256, one at 512) favour the spectral rule, by $0.00005$ to $0.0097$ nats.
Most of these differences are within seed noise (tuned losses vary by about $0.003$--$0.005$ between seeds), and the six pairs
are not independent (they reuse the same two to three seeds across widths and lengths), so the reversal is suggestive
rather than established. The clear effect is at short
horizons, where the $1/\md$ balance between Muon's and AdamW's learning rates is better; with longer training the
$1/\sqrt{\md}$ balance catches up and may pass it.

Longer runs also show a gap between loss on training windows and on validation documents that grows with width: at the
best learning rate (medians over seeds and rules), $+0.01$, $+0.03$ and $+0.05$ at widths 128, 256 and 512 after 4k steps, and $+0.01$, $+0.04$ and $+0.09$ after
8k. From 8k to 11k steps it does not grow further at widths 128 and 256 ($+0.00$ and $+0.04$). Mild memorization could bias
the larger models' optima and therefore the drift; we cannot rule this out. It should matter less for the tuned-loss
comparison, which pairs the two rules on the same data, widths and seeds.

\citet{qiu2025matrix} and \citet{zheng2026spectral} train for 100M and 300M tokens, about 24$\times$ and 73$\times$ our
1k-step runs. If our 1k--4k drift slope continued unchanged, 4.6 more doublings from $x\approx-0.91$ at 1k steps would
give $x\approx-0.65$ to $-0.54$, close to their $-0.5$. Our 11k-step runs, about 11$\times$ our shortest, already favour
the spectral rule slightly, which is consistent with training length explaining part of the disagreement; we cannot
show that it explains all of it.

The other main difference is weight decay: we keep $\eta\lambda$ constant across width, whereas \citet{qiu2025matrix} use
learning-rate-independent decay scaled by $1/\md$, and \citet{kosson2025wd} argue that weight decay, not $\mu$P alone,
governs update dynamics late in training. We reran both rules at widths 128--512 (1k steps, 2 seeds) with independent decay
$\lambda_{\text{hidden}} = \lambda_0/\md$, with $\lambda_0$ matched to our default at the base learning rate
(\cref{tab:wd}). Independent decay does not make the spectral rule transfer; its drift becomes somewhat more negative,
$-0.45$ against $-0.32$ (per seed $-0.38$ and $-0.52$ against $-0.28$ and $-0.37$), while the Muon-paper rule still transfers ($-0.04$). It also costs $0.010$--$0.024$ nats at
width 512. At 1k steps, then, weight-decay coupling does not explain the disagreement. We did not test it at long horizons,
where \citet{kosson2025wd} expect decay to matter most.

\begin{table}[t]
\centering
\caption{Weight-decay coupling at 1{,}000 steps (widths 128--512, depth 4, 2 seeds). Drift of the optimal base learning
rate in octaves per width doubling (per-seed values in parentheses) and best validation loss at width 512.}
\label{tab:wd}
\small
\begin{tabular}{llcc}
\toprule
Width rule & Weight decay & Drift & Loss at width 512 \\
\midrule
Muon-paper ($1/\md$) & coupled ($\eta\lambda$ constant) & $+0.01$ ($-0.03$, $+0.05$) & 4.703 \\
Muon-paper ($1/\md$) & independent ($\propto 1/\md$) & $-0.04$ ($-0.06$, $-0.03$) & 4.727 \\
Spectral ($1/\sqrt{\md}$) & coupled ($\eta\lambda$ constant) & $-0.32$ ($-0.28$, $-0.37$) & 4.740 \\
Spectral ($1/\sqrt{\md}$) & independent ($\propto 1/\md$) & $-0.45$ ($-0.38$, $-0.52$) & 4.750 \\
\bottomrule
\end{tabular}
\end{table}

For practitioners: the Muon-paper rule's per-seed drift stayed within about $\pm0.2$ at every training length we tested, so
it transfers in all our settings and is clearly the better rule for short runs. For long runs the choice matters little
at our widths, and the spectral rule may become preferable; a team whose production runs are much longer than its proxies
should compare the two rules on its own proxy at its own training length.

\subsection{Muon variants: NorMuon helps deeper models}
\label{sec:variants}

We tested two recent Muon variants that keep Muon's update scale: Polar Express~\citep{amsel2025polar}, which replaces the
Newton--Schulz coefficients with per-iteration optimal ones, and NorMuon~\citep{li2025normuon}, which normalizes each output
neuron's row of the orthogonalized update by its running RMS before rescaling to RMS 0.2. Both preserved CompleteP transfer
(width drift $+0.07$ for NorMuon, $0.00$ for Polar Express; depth drift $+0.01$ and $+0.04$).

When each optimizer is tuned separately (\cref{fig:target}b; 2 paired seeds, so each standard error has one degree of
freedom), NorMuon beats Muon at depth 8 ($-0.010 \pm 0.002$ SE) and 16 ($-0.015 \pm 0.003$), is inconclusive at depth 32
($-0.007 \pm 0.007$; per seed $-0.014$ and $+0.000$), and is slightly worse at depth 4 ($+0.004 \pm 0.001$). A linear trend
in $\log_2$ depth is not significant. At 256w$\times$8L and 4k steps NorMuon was again better at every learning rate tested
(3 seeds), but all optima sat on the top edge of that grid, so we cannot measure whether the tuned advantage changes with
training length. At transferred (not individually tuned) learning rates, NorMuon tied Muon at 512w$\times$4L
($+0.001 \pm 0.003$) and at 128w$\times$16L ($-0.006 \pm 0.003$, 3 seeds). Polar Express was worse in the 3-seed comparisons
($+0.019 \pm 0.004$ at 512w$\times$4L, $+0.008 \pm 0.001$ at 128w$\times$16L) and added nothing when combined with NorMuon.
The NorMuon effect is small and rests on few seeds; we do not have a mechanism for why it appears at depth 8--16 but not 4.

\subsection{A transfer law for width and training length}
\label{sec:law}

\begin{figure}[t]
\centering
\includegraphics[width=\linewidth]{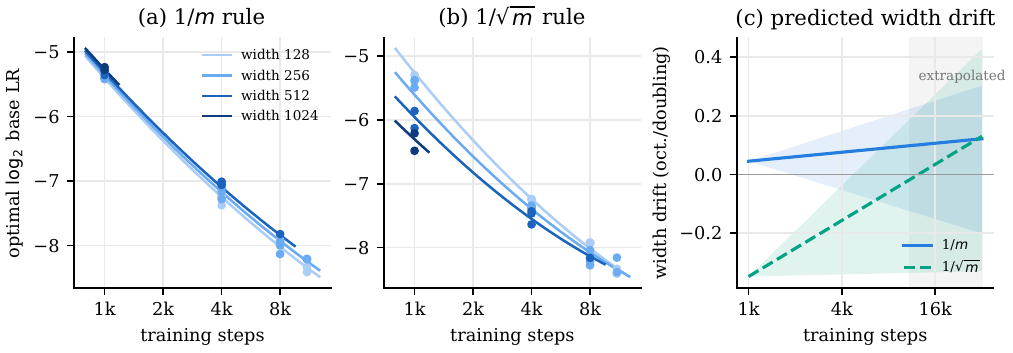}
\caption{The transfer law on FineWeb-edu. (a, b) Seed-level optimal base learning rates (points) and \cref{eq:law} (lines)
for each width rule. (c) Predicted width drift against training length; bands use the 90\% bootstrap interval of $s$.
Beyond 11k steps (shaded) the curves are extrapolations.}
\label{fig:law}
\end{figure}

To make these findings usable, we fit one equation per width rule to the seed-level optima of the width sweeps at depth 4
(widths 128--512 at 1k--8k steps, 1024 at 1k, and 128--256 at 11k; 28 optima per rule):
\begin{equation}
\log_2\eta^*(m,T) = a + b\,t + q\,t^2 + (d + s\,t)\log_2 m, \qquad t=\log_2(T/1000),\quad m = \text{width}/128 .
\label{eq:law}
\end{equation}
Here $b$ and $q$ describe how the optimum moves with training length, $d$ is the width drift at 1k steps and $s$ is the
change in that drift per doubling of steps (\cref{tab:law}, \cref{fig:law}). For the Muon-paper rule, $s=+0.015$ (90\%
bootstrap interval $-0.049$ to $0.052$): its width drift does not detectably change with training length, so it transfers
at every length we tested (only widths 128--256 at 11k). For the spectral rule, $s=+0.096$ (interval $0.004$ to $0.155$): its drift starts at $-0.35$ and
rises, reaching zero near 12k steps; the interval only just excludes zero. For both rules the optimum falls about one
octave per doubling of steps at first and more slowly later ($q>0$). Predicting each held-out seed's optima from the other
seeds' fit gives an error of 0.084 octaves (Muon-paper rule) and 0.120 octaves (spectral). The intervals come from 2{,}000
bootstrap resamples of (width, steps) cells. A form in tokens per parameter instead of steps fits equally well, so this data
cannot tell the two apart.

\begin{table}[t]
\centering
\caption{Coefficients of \cref{eq:law} on FineWeb-edu, with 90\% bootstrap intervals over (width, steps) cells.}
\label{tab:law}
\small
\setlength{\tabcolsep}{4pt}
\begin{tabular}{lcccc}
\toprule
Coefficient & \multicolumn{2}{c}{Muon-paper rule ($1/\md$)} & \multicolumn{2}{c}{Spectral rule ($1/\sqrt{\md}$)} \\
 & estimate & 90\% interval & estimate & 90\% interval \\
\midrule
$b$ (length) & $-1.02$ & $-1.12$ to $-0.77$ & $-1.13$ & $-1.36$ to $-0.89$ \\
$q$ (curvature) & $+0.049$ & $-0.001$ to $0.079$ & $+0.071$ & $0.016$ to $0.118$ \\
$d$ (width drift at 1k) & $+0.05$ & $0.00$ to $0.20$ & $-0.35$ & $-0.47$ to $-0.11$ \\
$s$ (drift change per doubling) & $+0.015$ & $-0.049$ to $0.052$ & $+0.096$ & $0.004$ to $0.155$ \\
\bottomrule
\end{tabular}
\end{table}

One mechanism would explain the law and the tuned-loss reversal of \cref{sec:length} together: both rules scale the AdamW
groups the same way and differ only in Muon's hidden learning rate, so if the hidden matrices tolerate relatively larger
learning rates at width as training lengthens, the spectral rule's drift would relax while the Muon-paper rule's optimum
stays put but its hidden matrices become under-driven. The transaction experiment below weakly argues against this account
(\cref{sec:tabformer}).

\section{Out-of-domain test: credit-card transactions}
\label{sec:tabformer}

Before running anything on a second domain, we registered eight predictions derived from \cref{eq:law} (repository file
\texttt{paper/predictions\_tabformer.json}; the commit date records the registration). We then trained the same model
family on IBM's TabFormer synthetic credit-card transactions~\citep{altman2019synthesizing,padhi2021tabformer}: 24.4M
transactions from 2{,}000 users. Each transaction becomes eight field tokens (amount, hour, time since the previous
transaction, chip use, merchant category, merchant, state and errors), so a 128-token window holds 16 consecutive
transactions of one user; the fraud label is never an input. The 200 users with id divisible by 10 are held out. With
22.0M training transactions (176M tokens), even the longest run (16k steps) sees 37\% of the data. The 290 runs cover
widths 128--1024, depths 4--16 and 1k--16k steps. Every learning-rate grid after one calibration sweep was centred on
the law's prediction and extended automatically when the optimum fell on an edge.

\paragraph{As registered, 3 of 8 predictions were confirmed} (\cref{tab:preds}): the spectral rule's drift rises with
training length (P4), the optimum falls with length and the fall slows (P5), and depth transfers (P7). The other five
were refuted. Anchored on the calibration optimum, the FineWeb law missed the other optima by 1.32 octaves (P8).

\begin{table}[t]
\centering
\caption{Registered predictions for TabFormer, scored on loss on held-out users as registered. $\pm$ is one standard
error from the fit. P4 passes its registered threshold, but $s$ is not significantly above zero.}
\label{tab:preds}
\small
\begin{tabular}{p{0.6cm}p{7.6cm}p{4.6cm}l}
\toprule
& Prediction & Measured & Verdict \\
\midrule
P1 & 1/$\md$ rule: $|$width drift$|<0.25$ at every length & $-0.03$, $+0.58$, $+0.32$, $+2.69$ (1k--16k) & refuted \\
P2 & 1/$\md$ rule: $s$ within $\pm0.06$ & $s=+0.29\pm0.13$ & refuted \\
P3 & spectral drift at 1k $<-0.15$ & $-0.14$ & refuted \\
P4 & spectral $s>+0.03$ & $s=+0.16\pm0.15$ & confirmed \\
P5 & $b\in[-1.3,-0.7]$ and $q>0$ & $b=-0.96$, $q=+0.11$ & confirmed \\
P6 & spectral$-$1/$\md$ tuned loss at width 512: $>0.01$ at 1k, smaller at 8k & $+0.004$ at 1k, $+0.002$ at 8k & refuted \\
P7 & $|$depth drift$|<0.25$ (4--16 layers) & $-0.11$ & confirmed \\
P8 & anchored FineWeb law, RMSE $<0.30$ octaves & 1.32 & refuted \\
\bottomrule
\end{tabular}
\end{table}

\begin{figure}[t]
\centering
\includegraphics[width=\linewidth]{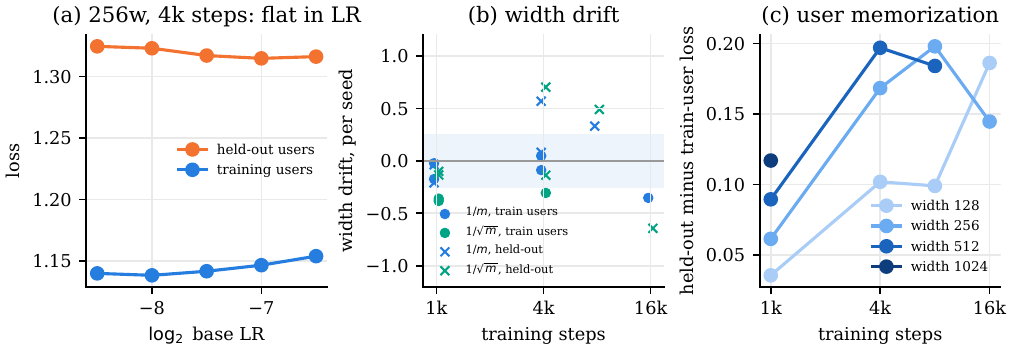}
\caption{TabFormer. (a) Loss against learning rate at 256w, 4k steps (mean of two seeds): flat on held-out users, a clear
optimum on training users' windows. (b) Per-seed width drift on both metrics; the shaded band is $\pm0.25$. (c) Held-out-user
minus training-user loss at the learning rate that is best on held-out users (Muon-paper rule).}
\label{fig:tabformer}
\end{figure}

\paragraph{The registered metric could not resolve the optima.} On held-out users the loss barely depends on the learning
rate: one octave from the best grid point raises it by 0.009 nats (median), while two seeds at the same learning rate
differ by 0.005 (median; 0.013 at the 90th percentile). Each optimum is therefore located only to within about an
octave, and drifts swing between seeds (for the Muon-paper rule at 4k steps, $+0.08$ and $+0.57$). The cause is that the
models learn the training users: at the learning rate that is best on held-out users, loss on training users' windows
falls from 1.31 to 1.12--1.28 while held-out-user loss stays at 1.31--1.35, and the gap broadly grows with width and
length, from 0.04 (128 wide, 1k steps) to about 0.20 (\cref{fig:tabformer}c). TabFormer has only 2{,}000 synthetic users, about 12k transactions each, so what
separates good from bad training here is mostly how much of each training user's habits a model absorbs. The registration
did not include a check that the metric could locate an optimum; it should have.

\paragraph{Exploratory: loss on training users' windows.} Loss on random windows of the training users, most of which no
run trained on, measures in-distribution generalization: the realistic case for a foundation model that scores the
customers it was pretrained on. This analysis was not registered, and its resolution is still modest (one octave: 0.008
nats; seed noise: 0.005). On it, the width and depth findings resemble the text results, and the training-length findings do not
(\cref{tab:tabformer}, \cref{fig:tabformer}b). The Muon-paper rule transfers across width at 1k--4k steps: per-seed drift
$-0.02$ and $-0.17$ at 1k steps, and $-0.09$ and $+0.05$ at 4k. At 8k--16k this metric cannot test it: at 8k the optima
fall on grid edges (the grids were extended only for edges on the registered metric), and at 16k only two widths and one
seed remain (drift $-0.35$). The spectral rule under-scales by almost exactly the FineWeb amount
($-0.38$ and $-0.36$ per seed at 1k; FineWeb $-0.39$ and $-0.32$). Depth transfers with $\alpha=1$ (drift $-0.03$ over 4--16 layers, seed-averaged; the 8-layer optimum sits 0.6 octaves
lower than the other two, so the pattern is not monotone). But
the optimum falls faster with training length ($b=-1.38\pm0.15$ against $-1.02$), and the spectral rule's drift does not
catch up ($s=+0.03\pm0.05$ against $+0.10$). Anchored on one TabFormer optimum, the FineWeb law predicts the other
optima with an error of 0.40 octaves (Muon-paper rule) and 0.37 (spectral), against an in-sample residual of 0.23 for a
five-coefficient fit to the TabFormer data itself, a comparison that favours the in-sample fit. The tuned loss shows a
sign change of about the size of seed noise (spectral minus Muon-paper at width 512: $+0.003$ and $+0.009$ at 1k steps,
$-0.003$ and $-0.006$ at 4k, $-0.004$ at 8k; FineWeb's 1k gap was $0.037$) even though the spectral drift stays put, which
weakly argues against the mechanism proposed in \cref{sec:law}.

\begin{table}[t]
\centering
\caption{Exploratory comparison: TabFormer measured on training users' windows (not registered) against FineWeb-edu.
Per-seed drifts use cells with at least three widths whose optima are not on a grid edge.}
\label{tab:tabformer}
\small
\begin{tabular}{p{4.3cm}p{6.4cm}p{3.6cm}}
\toprule
& TabFormer (training users) & FineWeb-edu \\
\midrule
1/$\md$ width drift, per seed & 1k: $-0.02$, $-0.17$; 4k: $-0.09$, $+0.05$; 8k: untestable & 1k: $+0.03$, $+0.05$ \\
1/$\sqrt{\md}$ width drift, per seed & 1k: $-0.38$, $-0.36$; 4k: $-0.31$ & 1k: $-0.39$, $-0.32$ \\
$s$, 1/$\md$ / 1/$\sqrt{\md}$ ($\pm$ one SE) & $-0.01\pm0.05$ / $+0.03\pm0.05$ & $+0.015$ / $+0.096$ \\
$b$, $q$ (1/$\md$) & $-1.38$, $+0.13$ & $-1.02$, $+0.05$ \\
depth drift, $\alpha=1$ & $-0.03$ (4--16 layers) & $+0.04$ (4--32 layers) \\
law residual; anchored FineWeb law error & 0.23; 0.40 octaves & 0.08 \\
\bottomrule
\end{tabular}
\end{table}

\paragraph{Fraud probe.} A logistic-regression probe on the last transaction's mean hidden state, trained and tested on
disjoint held-out users (12.6\% fraud after subsampling negatives), reached average precision 0.881 with an untrained
512w$\times$8L model, 0.865--0.869 after 2k steps at the transferred learning rate and at half and twice it, and 0.884
after 8k steps (one run each). Untrained features match trained ones, so TabFormer's fraud labels are predictable from
untrained features of the input window, and this probe cannot rank pretraining quality.

\paragraph{What carries over.} On the exploratory metric, the width and depth parts of the recipe (1/$\md$ for Muon's
hidden learning rate, $\alpha=1$ with no depth factor, a proxy of at least four layers) behaved as on text, for width at
1k--4k steps, on synthetic data with two seeds. The training-length coefficients did not: they must be measured on one's
own data, for example by anchoring \cref{eq:law} on two proxy sweeps at different lengths.

\section{Related work}
\label{sec:related}

\paragraph{Hyperparameter transfer.} $\mu$P~\citep{yang2022tp5} established zero-shot transfer across width;
\citet{yang2023tp6} and \citet{bordelon2023depthwise} extended it to depth with $L^{-1/2}$ branch scaling, and CompleteP
~\citep{dey2025completep} argued for $L^{-1}$. \citet{mlodozeniec2025completed} add rules for batch size and training
duration (for AdamW) and per-module multipliers, and tune on a 4-layer proxy. \citet{kosson2025wd} argue that weight decay
matters more than $\mu$P for transfer in practice.

\paragraph{Spectral optimizers and transfer.} \citet{essential2025muon} validate Muon with the Adam $\mu$P table across
width. \citet{qiu2025matrix} study width and depth scaling for Shampoo, SOAP and Muon and prescribe
$\eta\propto\sqrt{d_{\text{out}}/d_{\text{in}}}$ with independent weight decay; \citet{zheng2026spectral} derive spectral
conditions for joint width-depth scaling and give $1/\sqrt{\md}$ for Kimi-scaled Muon. \citet{pot2026scion} analyse
constrained spectral optimizers (Scion) under CompleteP-style residual scaling and observe learning-rate transfer across
depth for appropriately chosen residual scaling. Our depth results for $\alpha=1$ are consistent with these works; our width
result agrees with \citet{essential2025muon} at short training lengths and moves toward \citet{qiu2025matrix,zheng2026spectral}
as training lengthens.

\paragraph{Muon variants.} NorMuon~\citep{li2025normuon} and Polar Express~\citep{amsel2025polar} report gains over Muon at
100M+ parameters and 1B+ tokens. We find a smaller, depth-dependent gain for NorMuon and none for Polar Express at our scale.

\section{Limitations}
\label{sec:limits}

\begin{itemize}
  \item \textbf{Scale.} Models have at most 59M parameters and runs at most 45M tokens on text (one epoch) and 66M on
        transactions, on two T4 GPUs. Published CompleteP
        and Muon results are one to two orders of magnitude larger, and finite-size effects (such as the 2-layer shift) may
        change with scale.
  \item \textbf{Seeds.} Most sweeps use one seed; the rule comparison, depth transfer, training-length analysis and NorMuon
        comparisons use 2--3. On TabFormer, 512 wide at 8k steps, 256 wide at 16k and the fraud probes have one seed. Drift differences below about 0.15 octaves per doubling are within noise.
  \item \textbf{Architecture and data.} One architecture (pre-LayerNorm GPT, tied embeddings, GELU, context 128); the main
        results use one dataset, with one synthetic second domain (\cref{sec:tabformer}).
        Untied output layers, RMSNorm, SwiGLU or QK-norm need their own rules.
  \item \textbf{Exponent reading.} Converting a rule's drift into an implied exponent assumes the hidden-matrix learning rate
        dominates; the two rules imply somewhat different exponents ($-0.88$ vs $-0.61$ at 4k steps), so we rely on
        within-rule comparisons.
  \item \textbf{AdamW baseline.} AdamW was tuned over learning rate, warmup and $\beta_2$ only, and its depth transfer was poor in
        our setting; the Muon--AdamW loss gap should not be read as a general efficiency claim.
  \item \textbf{Long runs.} Runs of 4k--11k steps show train/validation gaps of up to $+0.09$ that grow with width, a possible
        confound for the training-length analysis. Our 11k-step evidence covers widths 128--256 only, and the weight-decay
        ablation ran at 1k steps only.
  \item \textbf{Statistics.} Transfer thresholds are conventions; standard errors with 2--3 seeds and shared base-width runs
        are rough, so we report per-seed values throughout.
  \item \textbf{Depth ablation.} $\alpha=\tfrac12$ differs from $\alpha=1$ in both its residual scaling and its
        $\Lm^{-1/2}$ learning-rate factor; an ablation that changes only the learning-rate factor is the clearest follow-up.
  \item \textbf{The law.} Five coefficients fitted on 28 optima per rule from one domain; its training-length part did not
        transfer to transactions, and beyond 11k steps or width 1024 it is untested on text.
  \item \textbf{Out-of-domain test.} TabFormer is synthetic, with 2{,}000 users; the registered metric could not resolve the
        optima, and the replication on training users' windows is exploratory, with modest resolution. A real transaction
        dataset with a time-based split is the right next test.
\end{itemize}

\section{Conclusion}

For a Muon/AdamW hybrid at small scale, CompleteP's transfer survives the optimizer swap if three choices are made: keep
the AdamW $\mu$P width table for Muon's hidden learning rate (with Kimi update scaling), use $\alpha=1$ with no depth factor
on that learning rate, and tune on a proxy with at least four layers. On synthetic credit-card transactions these
choices behaved the same way on an exploratory metric (two seeds; width tested at 1k--4k steps), though not on the
registered one, which could not resolve the optima. Learning rates must be re-tuned when training length
changes. The Muon-paper width rule's advantage over the spectral rule is large at short horizons and gone by 4k steps,
with the spectral rule slightly ahead by 8k--11k; this may explain part of why recent work, using longer runs, prescribes
the spectral rule, while weight-decay coupling does not at 1k steps. How the optimum moves with training length, by contrast,
differed between text and transactions, so it should be measured on one's own data. Testing these findings at larger
scale, on real transaction data with a time-based split, and with other architectures, is the natural next step.

\paragraph{Code and reproducibility.} Repository:\\ \url{https://github.com/starlton/muon-completep-transfer}. It holds the
\texttt{cpmuon} library (\texttt{pip install cpmuon}) with its tests, both notebooks, every run's cached result, the
registered predictions, and the scripts that regenerate each figure and number in this report
(\texttt{paper/make\_figures.py}, \texttt{paper/fit\_law.py}, \texttt{paper/analyze\_v8.py}).

\bibliographystyle{plainnat}
\bibliography{refs}

\appendix

\section{AdamW baseline tuning}
\label{app:adamw}

\begin{figure}[h]
\centering
\includegraphics[width=\linewidth]{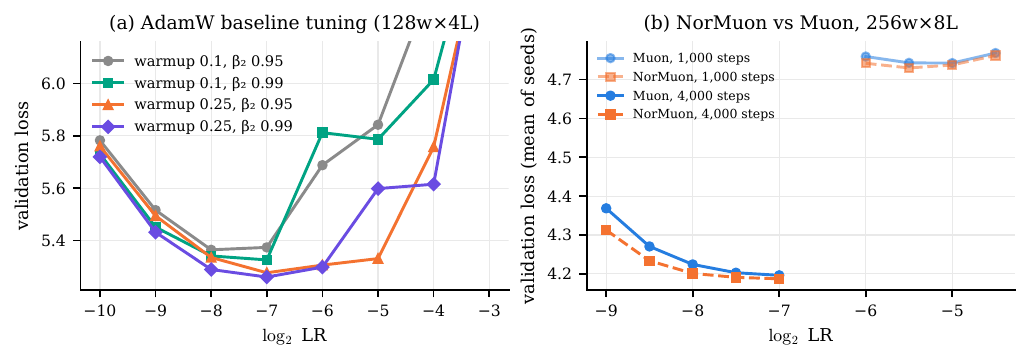}
\caption{(a) AdamW tuning at 128w$\times$4L. (b) Muon and NorMuon at 256w$\times$8L, 1k and 4k steps (mean over seeds).}
\label{fig:adamw}
\end{figure}

In early runs the AdamW control's loss-versus-learning-rate curves were jagged, a sign of instability. We swept warmup
fraction $\in\{0.1, 0.25\}$ and $\beta_2\in\{0.95, 0.99\}$ at 128w$\times$4L (\cref{fig:adamw}a). Best losses were 5.364
(0.1, 0.95), 5.326 (0.1, 0.99), 5.276 (0.25, 0.95) and 5.260 (0.25, 0.99); all AdamW results use the last setting.

\section{Telescoping sweep}
\label{app:telescope}

Following \citet{essential2025muon}, we ran a telescoping search over $(\eta,\lambda)$ for CompleteP + Muon: a $5\times5$
grid at width 128, then $3\times3$ grids at widths 256 and 512, each centred on the previous best with half the log-spacing.
The best $\log_2\eta$ moved $-4.75\to-5.62\to-5.19$ and the best $\log_2\lambda$ $-4.00\to-3.25\to-3.62$; the largest move
between levels was 0.88 octaves. At both refined levels the best point lay on the edge of its $3\times3$ grid, so the search
had not converged and these values are indicative only.

\section{Per-seed results}
\label{app:seeds}

\begin{table}[h]
\centering
\caption{Width drift per seed at 1k steps (widths 128--1024, depth 4).}
\small
\begin{tabular}{lrrr}
\toprule
Rule & Seed & Drift & Implied exponent \\
\midrule
Muon-paper ($1/\md$) & 0 & $+0.03$ & $-0.97$ \\
Muon-paper ($1/\md$) & 1 & $+0.05$ & $-0.95$ \\
Spectral ($1/\sqrt{\md}$) & 0 & $-0.39$ & $-0.89$ \\
Spectral ($1/\sqrt{\md}$) & 1 & $-0.32$ & $-0.82$ \\
\bottomrule
\end{tabular}
\label{tab:seeds}
\end{table}

\begin{table}[h]
\centering
\caption{Optimal $\log_2\eta$ by depth per seed (width 128, 1k steps) and drift from a 4-layer base.}
\small
\begin{tabular}{llrrrrrrr}
\toprule
Variant & Seed & $L{=}2$ & 3 & 4 & 8 & 16 & 32 & Drift (from 4) \\
\midrule
CompleteP $\alpha=1$ & 0 & $-5.83$ & $-5.71$ & $-5.31$ & $-5.22$ & $-5.32$ & $-5.23$ & $+0.01$ \\
CompleteP $\alpha=1$ & 1 & $-5.77$ & $-5.37$ & $-5.40$ & $-5.70$ & $-5.23$ & $-5.30$ & $+0.08$ \\
$\mu$P only ($\alpha=0$) & 0 & $-5.83$ & $-5.46$ & $-5.40$ & $-5.37$ & $-5.35$ & $-5.31$ & $+0.03$ \\
$\mu$P only ($\alpha=0$) & 1 & $-5.77$ & $-5.48$ & $-5.48$ & $-5.36$ & $-5.29$ & $-5.31$ & $+0.06$ \\
CompleteP $\alpha=\tfrac12$ & 0 & $-5.83$ & $-5.54$ & $-5.09$ & $-4.92$ & $-4.59$ & $-4.45$ & $+0.23$ \\
CompleteP $\alpha=\tfrac12$ & 1 & $-5.77$ & $-5.54$ & $-5.22$ & $-4.83$ & $-4.48$ & $-4.41$ & $+0.28$ \\
\bottomrule
\end{tabular}
\end{table}

\end{document}